\documentclass{article}
\usepackage{arxiv}
\usepackage[T1]{fontenc}
\usepackage{amsmath,amssymb,graphicx,booktabs,microtype,xcolor}
\usepackage[round,authoryear]{natbib}
\usepackage{caption}
\usepackage[bottom]{footmisc}
\definecolor{sea}{HTML}{116C84}
\usepackage[colorlinks,allcolors=sea,hyperfootnotes=false]{hyperref}
\hypersetup{
  pdfauthor={Bin Hu},
  pdftitle={Causal Mask in One Neuron},
  pdfkeywords={Causal Masking, Bidirectional Attention, Attention Sinks, Massive Activations, Activation Patching, Mechanistic Interpretability}
}
\title{Causal Mask in One Neuron}
\author{Bin Hu\\
\normalfont Department of Computer Science\\
\normalfont University of Maryland\\
\normalfont\href{mailto:hubin@umd.edu}{\texttt{hubin@umd.edu}}}
\renewcommand{\undertitle}{}
\renewcommand{\headeright}{Work in Progress}
\renewcommand{\shorttitle}{\small\scshape Causal Mask in One Neuron}
\date{}
\newcommand{\loss}{\mathcal L}
\begin{document}
\maketitle
\vspace{-2.85em}
\begingroup
\renewcommand{\thefootnote}{}
\footnotetext{Work in progress. Code: \href{https://bin-hu.com/cm-neuron}{\texttt{bin-hu.com/cm-neuron}}}
\endgroup
\raggedbottom
\begin{abstract}
Removing the causal mask from a pre-trained language model can sharply increase next-token loss even though the last position already sees the entire prefix. We find that much of this increase can be reversed by letting one arbitrarily chosen interior token attend only to itself in every layer, or even by editing a single feedforward neuron at that position. We can identify this neuron and determine its activation value using only single-token inputs. Setting the neuron to this fixed value at the same position recovers a median of over 85\% of the excess loss across 14 pre-trained models without an added BOS token while attention remains fully bidirectional.
\end{abstract}
\vspace{\dimexpr0.25em+4pt\relax}
{\small\centering
Massive Activations, Activation Patching, Mechanistic Interpretability\par}
\vspace{\dimexpr-0.3em+4pt\relax}

\section{Introduction}
\begin{figure}[!b]
\centering\includegraphics[width=.98\linewidth]{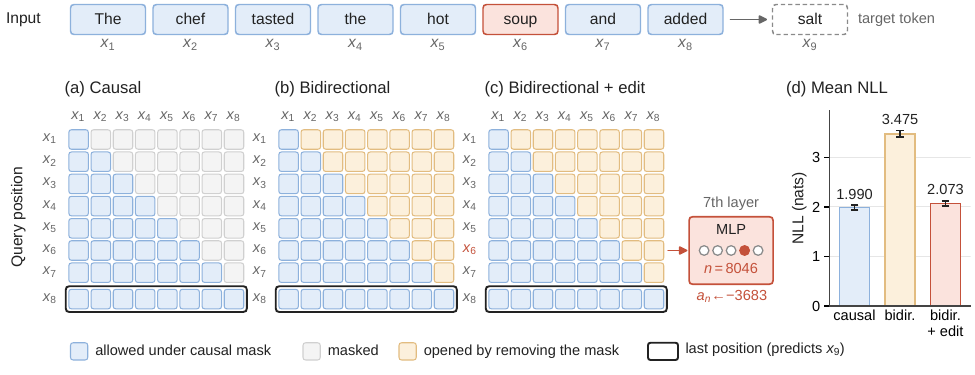}\captionsetup{skip=3pt}
\caption{In (a--c), each row shows which tokens the token at that position can attend to. The last input token can always attend to the entire prefix. The target \emph{salt} is outside the prefix. In (c), $a_n$ denotes the activation of neuron $n$. The red dot marks neuron 8046. In (d) we report mean next-token loss (NLL in nats, lower is better) for Qwen3-4B-Base on 3,900 documents without an added BOS token, averaging equally over prefix lengths 64, 256 and 512, with 95\% bootstrap intervals.}\label{fig:open}\end{figure}

Consider a language model predicting what follows \emph{The chef tasted the hot soup and added}. With causal attention, \emph{soup} can read earlier positions but not \emph{added}. The model makes its prediction from the last position, which can already attend to the entire prefix (Figure~\ref{fig:open}a).

With bidirectional attention, \emph{soup} can depend on \emph{added}. The last position may now read a different representation at every earlier position. On natural text, this change increases next-token loss by about 75\% in Qwen3-4B (Figure~\ref{fig:open}b--d). We ask how much of that increase we can reverse by changing the representation at just one position.

\begingroup\enlargethispage{6pt}\setlength{\parskip}{3pt}\linespread{1.0}\selectfont
\looseness=-1 We arbitrarily choose the sixth position for intervention, where \emph{soup} appears in our example. With attention fully bidirectional, setting the activation of neuron 8046 in the seventh layer to $-3683$ at this position recovers about 94\% of the increase in loss. For every test passage, we apply the same edit at this position, and the model weights remain unchanged.

The choice of layer, neuron, and activation value follows from a simple measurement. We feed the model one token at a time so that each token can attend only to itself. We use these single-token inputs to locate the layer, identify a neuron that contributes strongly to the hidden state, and measure its typical activation. This selection is independent of evaluation loss.

\looseness=-1 We can reproduce this single-token computation inside a passage by allowing a token to attend only to itself, a restriction we call \emph{isolation}. Under causal attention, the first token is already isolated. We will show that an interior token can serve a similar role and that editing a single neuron can reproduce much of the benefit of isolation under fully bidirectional attention. But how much does the model actually rely on this neuron when the token is isolated? We investigate whether other neurons can take its place and whether the same benefit can be restored at another position.

\enlargethispage{1pt}\section{Removing the Causal Mask}
\looseness=-1 We take prefixes $x_1,\ldots,x_T$ from Pile-10k, a subset of The Pile dataset \citep{pile}. Under both causal and bidirectional attention, we use the state at the final input position $T$ to predict $x_{T+1}$, which lies outside the input. We score only this position because bidirectional attention would let earlier positions read the very next token they are asked to predict. We report $-\log p(x_{T+1}\mid x_1,\ldots,x_T)$ in nats. We use the same 3,900 documents for all 14 models. Each model tokenizes each document once and makes three predictions, after 64, 256 and 512 tokens. The corresponding text spans and prediction targets can differ across tokenizers. For each model, we use the same prefixes across all attention configurations and neuron interventions. Only the Llama and Mistral tokenizers in our study prepend a beginning-of-sequence (BOS) token by default. We omit BOS so that all 14 models begin with a text token in the main evaluation. Section~\ref{sec:scope} examines the effect of restoring BOS.

\looseness=-1 To see where the causal and bidirectional computations first differ, consider the first two attention layers. In the first layer, the query at the last input position reads the same keys and values in both cases (row $x_8$ in Figure~\ref{fig:routes}a). Under bidirectional attention, queries at earlier positions can also read tokens to their right, potentially changing their hidden states. In the second layer, the query at the last input position may therefore read different keys and values derived from these states.

\begin{figure}[!b]\centering
\includegraphics[width=.90\linewidth,trim=0 0 0 2.5bp,clip]{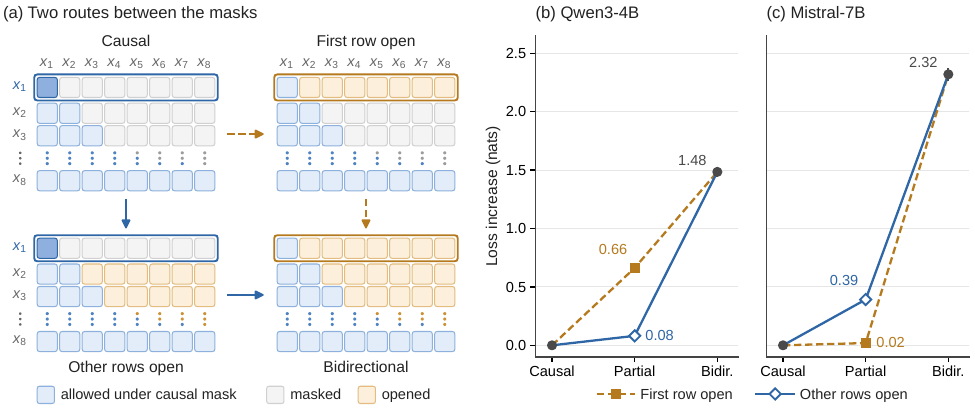}
\caption{(a) Two routes from causal to bidirectional attention. Each mask applies in every layer. Rows 4--7 are omitted. (b, c) Loss increases over the causal baseline on the same 3,900 documents as Figure~\ref{fig:open}. Bars show paired 95\% bootstrap intervals. In Mistral-7B, the first step on the dashed path costs just 0.02 nats, yet reversing the last step on the blue path recovers about 83\% of the loss increase. Table~\ref{tab:other} examines the role of other tokens when the first token gains access to the entire prefix.}\label{fig:routes}\end{figure}

\looseness=-1 The first one is unusual among these earlier positions. Under the causal mask the first token can read only itself, yet every other token can read it. A representation independent of the rest of the passage can thus influence the prediction throughout the network.

\looseness=-1 To measure the cost of allowing the first token to attend to the entire prefix (row $x_1$ in Figure~\ref{fig:routes}a), we take two routes from causal to bidirectional attention (Figure~\ref{fig:routes}a). At their common endpoint, loss in Qwen3-4B has risen by 1.484 nats (Figure~\ref{fig:routes}b). On the dashed path, we first allow the first token to attend to the entire prefix while the others retain causal attention. Loss rises by 0.663 nats. On the blue path, we first allow all other tokens to attend to the entire prefix while the first token still attends only to itself. Loss rises by just 0.081 nats.

\endgroup
\begingroup\setlength{\intextsep}{6pt}\linespread{1.0}\selectfont\setlength{\parskip}{4pt}
The last step on the blue path in Figure~\ref{fig:routes}b lets the first token read the entire prefix and costs an additional 1.403 nats. In all 14 models, this step costs more when the other tokens can already do so (Appendix~\ref{app:rows}). Reversing this step, we recover a median of 87.1\% of the loss increase simply by letting the first token attend only to itself.

\looseness=-1 Under causal attention, only the first token attends exclusively to itself. Under bidirectional attention, can we assign this role to an arbitrarily chosen interior token? To test this, we let the sixth token attend only to itself in every head and layer, while all other tokens can attend to the entire prefix. We do so regardless of which token occupies that position. Earlier work used isolation to study which tokens attract attention \citep{li,kiya}.

Isolating the sixth token in Qwen3-4B brings mean loss down from 3.475 to 2.068 nats. This takes us 94.8\% of the way back to the causal loss of 1.990. Isolating other interior tokens generally gives similar recovery (Appendix~\ref{app:checks}). To compare models with different initial losses, we measure the fraction of the increase recovered by an intervention $I$,
\begin{equation}
 R(I)=100\%\,\frac{\loss_{\rm bi}-\loss_I}{\loss_{\rm bi}-\loss_{\rm causal}}.
 \label{eq:R}
\end{equation}
Each loss is a mean over the same examples.

In our opening example, \emph{soup} can no longer read \emph{chef} or even \emph{hot}. Yet across passages, imposing this restriction at the sixth position helps the model predict the next token. What kind of representation does a token form when it can read only itself?

\section{From an Isolated Token to a Single Neuron}\label{sec:neuron}
\looseness=-1 Since an isolated token can attend only to itself, its attention weight on itself is always 1. Does its position in the sequence still matter? In the models we study, rotary positional embeddings (RoPE; \citealp{rope}) affect attention scores through the queries and keys. With only one available key, the attention head returns its own value vector regardless of the score. Since the remaining operations within a Transformer layer act separately at each position, the same token follows the same sequence of hidden states in exact arithmetic when it is first in a causal prefix, isolated inside a bidirectional prefix, or supplied as the entire input. Other tokens may still attend to it to different degrees.

\looseness=-1 This equivalence lets us study isolated tokens individually. We run Qwen3-4B on 256 single-token inputs sampled from its vocabulary. Let $h_\ell$ be the token's residual-stream vector after layer $\ell$. We compare the median residual-stream norm $\|h_\ell\|_2$ at each layer for these 256 single-token inputs with that at the sixth position in a separate set of 256 reference passages under bidirectional attention (Appendix~\ref{app:method}). For single-token inputs, the median norm jumps from 31.5 to 7,698.9 in the seventh layer and stays high for many layers (Figure~\ref{fig:locate}b).

\begin{figure}[!ht]
\centering\includegraphics[width=.91\linewidth]{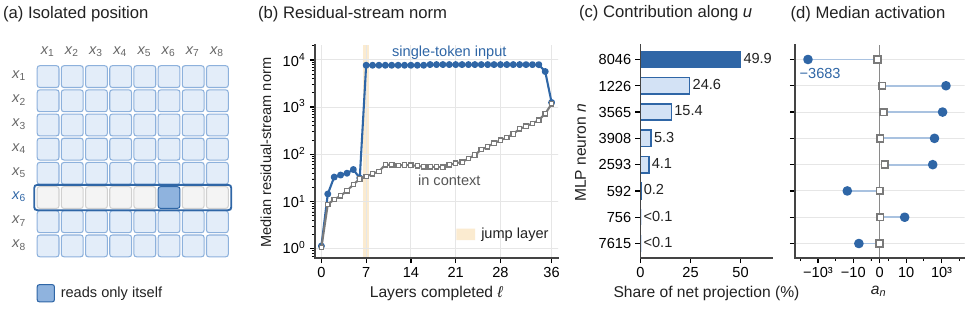}\captionsetup{skip=4pt}
\caption{Locating neuron 8046 in Qwen3-4B. (a) The sixth token attends only to itself, while all other tokens retain bidirectional attention. (b) Median residual norm after each layer for 256 single-token inputs and for the sixth token in a separate set of 256 reference passages under bidirectional attention. Yellow marks the jump layer (the seventh layer). (c) The eight largest contributions by magnitude in the selected layer, as shares of its net projection. We rank neurons in all three candidate layers along the same direction $u$, estimated just after the jump layer. (d) Median activations for the same neurons on a second set of 256 single-token inputs (filled circles) and in context (open squares), on a symmetric log scale.}\label{fig:locate}\end{figure}

\looseness=-1 No comparable jump occurs at the sixth position in the 256 reference passages. To hold token identity fixed, we turn to the first 1,000 documents in the evaluation set. We compare each document's sixth token alone and in context, and the contrast persists (Figure~\ref{fig:matched}, Appendix~\ref{app:checks}). In pre-trained language models, a few coordinates can account for much of this growth \citep{massive}. \citet{shi} observed a similar jump at the first token of Qwen3-4B. Together, these observations motivate us to identify the residual-stream coordinates and MLP neurons responsible for the sudden increase.

\newpage
Halfway through the network, we average the residual-stream vectors over the 256 single-token inputs and select the coordinate with the largest absolute mean. We trace this coordinate back through the first half of the network to find where the magnitude of its mean increases most. We examine the MLPs in that layer and its two neighbors. Since one neuron can affect many coordinates, we rank neurons by their contributions to the residual stream as a whole.

Let $a_n(x)$ be the activation of neuron $n$ before the MLP output projection and $w_n$ the corresponding column of the MLP output matrix. The MLP adds $\sum_n a_n(x)w_n$ to the residual stream.

To see which neurons contribute most to the residual stream of an isolated token, we use a second sample of 256 single-token inputs to estimate its mean direction. We define $u$ as the normalized mean residual vector just after the jump layer and use this same direction for all three candidate layers. A large activation can have little effect along $u$ if its output vector points elsewhere. The mean contribution of neuron $n$ along $u$ is
\begin{equation}
 C_n=\mathbb{E}_x[a_n(x)]\,\langle w_n,u\rangle.
\end{equation}
We take the earliest candidate layer whose MLP contributes substantially along $u$ (Appendix~\ref{app:method}). In Qwen3-4B this is the seventh layer (index 6), where we saw the jump. Neuron 8046 ranks first by $|C_n|$ and accounts for half the MLP's net projection $\sum_n C_n$.

This brings us back to the value we used in the opening example. On the second sample of 256 single-token inputs, neuron 8046 has a median activation of $-3683$, compared with $-0.243$ at the sixth position in the bidirectional reference passages. We choose the neuron and its value from single-token inputs and model weights alone. We repeat the selection ten times, each time with two fresh samples of 256 single-token inputs. For each of the 14 models, we always select the same layer and neuron.

\begin{figure}[!b]
\centering\includegraphics[width=.94\linewidth]{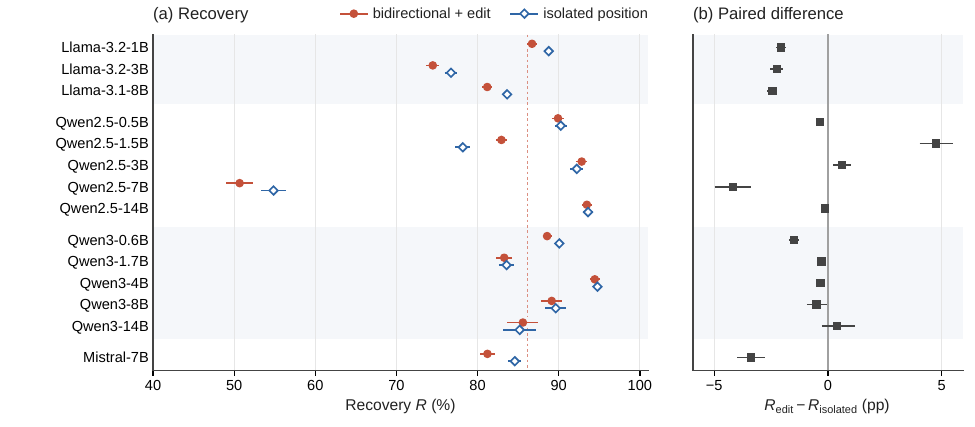}
\caption{Recovery with no BOS token added in any condition. (a) Each pair compares the neuron edit with token isolation at the sixth position on the same 3,900 documents. We compute recovery from mean losses weighted equally across prefix lengths 64, 256 and 512. The dashed line marks median recovery from the edit across the 14 models (86.1\%). (b) Edit minus isolation in percentage points (pp). The median absolute difference is 1.06 pp and the largest is 4.76 pp. Lines show 95\% paired bootstrap intervals.}\label{fig:main}\end{figure}

\section{A Single-Neuron Intervention}
We return to full passages and remove the isolation constraint. At the sixth position we overwrite the chosen neuron's activation just before the MLP output projection. If its original activation on this prefix is $a_n$ and its median activation on single-token inputs is $a^*$, the change to the residual stream at this step is $(a^*-a_n)w_n$. The replacement value is constant across passages, but the magnitude of the change depends on the original activation. Attention remains fully bidirectional in every layer.

For Qwen3-4B, mean loss falls from 3.475 nats to 2.068 with isolation and to 2.073 with the edit. Both are within 0.09 nats of the causal baseline.

Figure~\ref{fig:main} compares 14 base models from Llama~3, Qwen2.5, Qwen3 and Mistral, ranging from 0.5B to 14B parameters. The single-neuron edit recovers between 50.7\% and 94.4\% of the excess loss, with a median of 86.1\%. Within each model, we use the same intervention position, layer, neuron, and activation value at all three prefix lengths (64, 256 and 512 tokens). Moving the edit to other interior positions generally gives similar recovery (Appendix~\ref{app:checks}).

\looseness=-1 In Qwen2.5-7B, the only model with edit recovery below 70\%, the edit recovers 50.7\% of the excess loss and isolation recovers 54.9\%. The two interventions give similar results even where both leave considerable room for improvement. Across models the median absolute difference is 1.06 percentage points. In the main evaluation, all 14 estimates in Figure~\ref{fig:main}b fall within five percentage points of zero, though the paired 95\% interval for Qwen2.5-1.5B extends beyond that range.

\looseness=-1 Similar mean losses could hide large differences on individual prefixes. We therefore ask whether the two interventions also produce similar predictions on the same prefix. For each prefix we take the absolute gap between the bidirectional and isolated losses. The edit narrows this gap on average in all 42 combinations of model and length. The edited and isolated runs agree on the most likely next token on a median of 93.4\% of prefixes across models (Appendix~\ref{app:checks}).

\setlength{\textfloatsep}{10pt}
\looseness=-1 We also tested random edits matched to the norm of the selected neuron's contribution, $\|a^*w_n\|_2$. For each model, we tested 200 such edits on 128 documents at a prefix length of 256 tokens. Only one of the 200 exceeded the selected edit's gain in Qwen2.5-7B, and none matched it in the other 13 models. A closer comparison is with other strong contributors in the same layer. On the same prefixes, we tested 30 such neurons. In Qwen2.5-7B, all 30 achieved at least half the selected neuron's gain, compared with an average of just two in the other 13 models. Averaged over all 30 candidates, relative gains were 81.4\% and 6.3\%, respectively (Appendix~\ref{app:checks}).

\looseness=-1 Token isolation changes what the token attends to in every layer, yet a single-neuron edit in just one layer produces similar recovery. Why might such a localized intervention suffice? With the sixth token isolated, we save its residual-stream vector at the end of the layer containing the selected neuron. In a fully bidirectional run on the same passage, we replace the vector at the same position and layer with the saved vector, just once. In Qwen3-4B this recovers 94.7\% of the excess loss, compared with 94.8\% for keeping the token isolated throughout. Recovery is within five percentage points of full isolation in 13 models. In Mistral-7B it falls from 84.6\% to 79.0\% (Appendix~\ref{app:state}).

\looseness=-1 The isolated token's residual-stream vector has an unusually large norm, but increasing the norm alone does little. On 256-token prefixes from the first 256 evaluation documents, multiplying the corresponding vector under bidirectional attention by 100 recovers at most 1.4\% of the excess loss. Replacing it with the mean residual-stream vector of single-token inputs recovers a median of 88.4\% across models (Appendix~\ref{app:state}). One clue is that the next attention layer normalizes its input \citep{spike}. One neuron can change the direction of the residual-stream vector that other tokens read.

\begin{figure}[!b]
\centering\includegraphics[width=.92\linewidth]{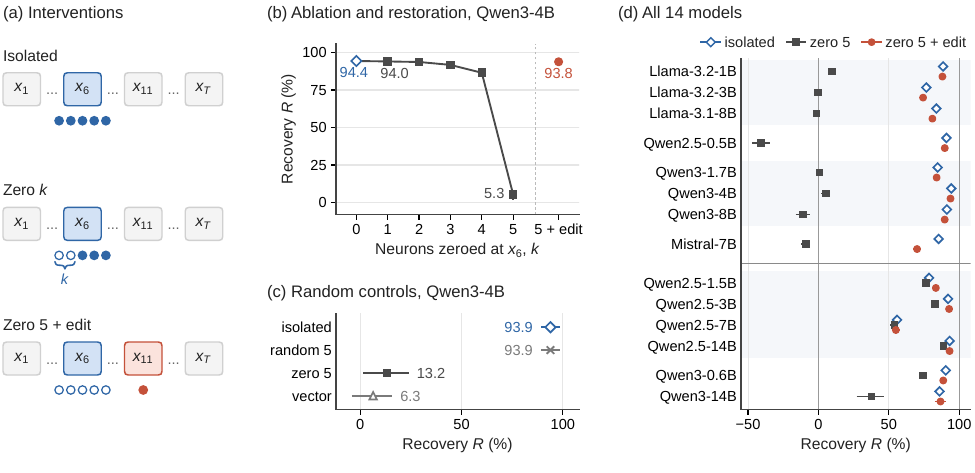}\captionsetup{skip=4pt}
\caption{Removing and restoring the benefit of isolation. (a) The sixth token $x_6$ remains isolated throughout. The brace marks the $k$ neurons set to zero at $x_6$ (open circles, $k=2$ here). (b) We zero one neuron at a time at $x_6$, then edit $x_{11}$ with all five still at zero. Panels (b) and (d) use 64-, 256- and 512-token prefixes from each of the same 1,000 documents. (c) On 256 documents at length 256, we zero five random neurons or subtract a norm-matched random vector (ten draws each). (d) The eight models above the divider fall below 20\% recovery after five removals. Lines show paired 95\% bootstrap intervals.}\label{fig:ablate}\end{figure}

\section{Removing and Restoring the Effect}
One neuron can reproduce much of the benefit of isolation. How much does the model rely on it when the token actually is isolated? We keep the sixth token isolated and set the neuron's activation there to zero. For each of the first 1,000 evaluation documents, we use prefix lengths of 64, 256 and 512 tokens.

\setlength{\parskip}{3pt}\linespread{0.97}\selectfont
In Qwen3-4B, removing neuron 8046 barely changes recovery, from 94.4\% to 94.0\% (Figure~\ref{fig:ablate}b). We then remove four more neurons, each time choosing the one whose removal most weakens the remaining projection along the difference between the mean isolated and bidirectional residual vectors (Appendix~\ref{app:zero}). With all five gone, recovery falls to 5.3\%.

Can we recover the benefit of isolation at another position? We apply the single-neuron edit at the eleventh position. The sixth token still reads only itself, and all five neurons there remain at zero. Giving neuron 8046 its median activation on single-token inputs at the eleventh position brings recovery back to 93.8\%.

Models vary in how much they rely on the neurons we remove (Figure~\ref{fig:ablate}d and Table~\ref{tab:zero}). In Qwen3-1.7B, removing just the selected neuron reduces recovery from 84.7\% to 0.6\%. In Qwen2.5-3B, removing all five brings recovery down only from 92.1\% to 82.9\%. After we zero five neurons, recovery falls below 20\% in eight of the 14 models. We apply the single-neuron edit at the eleventh position in all 14 models. In the eight models below 20\%, the edit raises recovery to 70.1--93.8\%.

{\interlinepenalty=10000
Would removing any five neurons do as much damage? We use 256-token prefixes from the first 256 evaluation documents. In Qwen3-4B, recovery stays at 93.9\% after removing five random neurons but falls to 13.2\% after removing the selected five (Figure~\ref{fig:ablate}c). In every model, recovery after removing the selected five falls below the average for ten random sets of five. Yet we can disrupt the isolated token's residual-stream vector with all five neurons intact. In Qwen3-4B, subtracting a random vector with the same norm as their combined contribution leaves just 6.3\% recovery. Table~\ref{tab:natural} reports both controls for all 14 models.\par}

\section{Scope and Limitations}\label{sec:scope}
So far, we have omitted the BOS token that the Llama and Mistral tokenizers in our study prepend by default. Across these four models, restoring BOS reduces the cost of removing the causal mask by 64.1--90.9\%. In both Mistral-7B and Llama-3.2-1B, simply adding BOS gives a lower bidirectional loss than editing without BOS. With BOS in place, the edit still lowers mean loss in all four models, though only slightly in Mistral-7B (Tables~\ref{tab:loss} and~\ref{tab:format}). Adding BOS reduces the excess loss available for either intervention to recover. In Llama-3.2-3B, both interventions yield lower final losses with BOS, even though recovery falls from 76.7\% to 46.1\% for isolation and from 74.5\% to 39.1\% for the single-neuron edit. The sensitivity to BOS is consistent with earlier observations that both token identity and initial position can influence attention sinks \citep{kiya}.

Median recovery declines for both interventions as prefixes grow longer. On the same 256 long documents without BOS, recovery falls from 91.4\% to 69.8\% for the edit and from 93.3\% to 67.9\% for isolation as we extend each prefix from 64 to 2,048 tokens. In Mistral-7B the two recover just 11\% and 15\%, respectively, at 2,048 tokens (Figure~\ref{fig:long}).

We measure recovery in mean next-token loss on fixed prefixes. Whether the benefits of these interventions persist over multiple generation steps remains unknown. Even after these interventions, earlier tokens can attend to later input tokens. (A more literal version of our title would be \emph{One Neuron Recovers Much of the Excess Loss Caused by Removing the Causal Mask}.) The same model can assign different next-token probabilities under the two interventions even when mean losses are similar. We still do not know why attending to the edited token's residual-stream vector improves prediction.

\section{Related Work}
Causal attention prevents a decoder from reading future targets during parallel training \citep{transformer}. Work on converting decoders into text encoders examines how well representations support downstream tasks when attention becomes bidirectional \citep{llm2vec,lin}. \citet{lin} find that attention can remain concentrated on the first token in converted layers. We measure how changes to the prefix representations affect prediction beyond the visible prefix.

A token that attracts a disproportionate share of attention is often called an attention sink \citep{sink}. One clue to why the first token so often becomes a sink is that its value never mixes with other tokens' values in its own attention update \citep{peng}. \citet{li} made an interior token a sink by giving it only its own key. With the same restriction, \citet{kiya} also observed unusually large activations at that position. The two effects can come apart when the model's normalization changes \citep{spike}. We ask how much of the increase in next-token loss after removing the causal mask can be reversed by isolating one interior token or by editing a single neuron while leaving attention fully bidirectional.

\citet{massive} found that replacing large residual coordinates with their empirical means barely changed perplexity. In Mistral-7B, our single-token measurements pick out a neuron familiar from earlier work. Neuron 7310 has one of the five largest absolute activations in its layer on a BOS input \citep{cards}, and a single weight in its output column stands out for its effect on the residual stream \citep{yu}. In the instruction-tuned version of Mistral-7B, \citet{yona} linked the same neuron to the unusually large hidden-state norms of both the first token and repeated tokens. Across all 14 models, we use single-token inputs both to identify a neuron and to determine the fixed activation we give it under fully bidirectional attention.

\endgroup
\begingroup\setlength{\parskip}{4pt}\linespread{1.0}\selectfont
\section{Conclusion and Discussion}
The causal mask is usually described by what it forbids. Our results point to something it also provides. In every causal prefix, one token can read only itself, yet every other token can read it. Preserving this property at the first token avoids a median of 87.1\% of the increase in next-token loss when all other tokens are allowed to attend to the entire prefix. An interior token can serve much the same role. The loss increase from removing the entire mask can therefore overstate the cost of letting the other tokens see what follows them.

Several positions can serve this role, and even a single neuron can supply much of the benefit. In Qwen3-4B, editing neuron 8046 recovers about 94\% of the excess loss. Yet zeroing that same neuron at the isolated token barely changes recovery. Zeroing it together with four others brings recovery down to 5.3\%. A successful single-neuron intervention can thus conceal considerable redundancy in how the model produces the same effect.

The causal mask guarantees this computation from the very first step of pre-training. When does the model begin to rely on it? Following a model through pre-training could reveal whether the benefit of isolating a token emerges alongside massive activations and attention sinks, and when a single neuron first becomes sufficient to reproduce much of that benefit.

\linespread{1.02}\selectfont
\setlength{\bibsep}{2.2pt}

\endgroup
\appendix
\setlength{\parskip}{3pt}\linespread{1.0}\selectfont\setlength{\intextsep}{8pt}\setlength{\textfloatsep}{12pt}
\section{Evaluation and neuron selection}\label{app:method}
\paragraph{Models.} Table~\ref{tab:loss} lists the pre-trained base models from Qwen2.5 \citep{qwen}, Qwen3 \citep{yang}, Llama~3 \citep{llama} and Mistral \citep{mistral}.

\paragraph{Prefixes.} We strip surrounding whitespace from each document in \texttt{NeelNanda/pile-10k} and tokenize it without special tokens. We keep all 4,156 documents containing at least 513 tokens under every tokenizer. After shuffling with seed 0, we set aside 256 reference documents and use the remaining 3,900 in that order. Unless noted, subsets start at the first evaluation document. We compute recovery from mean losses, weighting lengths equally.

\paragraph{Uncertainty.} We bootstrap documents 10,000 times (seed 0), keeping all lengths and conditions for each document together. We recompute ratios and paired differences on each draw and take the 2.5th and 97.5th percentiles as confidence limits. The gray \(\pm\) values in Tables~\ref{tab:mask}, \ref{tab:other}, \ref{tab:isoscan}, and~\ref{tab:patch}--\ref{tab:natural} give the average distance from the estimate to the two limits after rounding all three to the displayed precision.
\newcommand{\symCI}[2]{\tableNumber{#1}\,{\color{black!60}\(\scriptstyle\pm\)\fontsize{6}{7}\selectfont#2}}
\ExplSyntaxOn
\NewDocumentCommand{\tableNumber}{m}
  { \tl_if_head_eq_charcode:nNTF {#1} - { \(-\)\tl_tail:n {#1} } {#1} }
\NewDocumentCommand{\asymCI}{mmm}
  { \symCI{#1}{\appendix_ci_average:w #2\q_stop {#2}{#3}} }
\cs_new:Npn \appendix_ci_average:w #1.#2\q_stop #3#4
  {
    \exp_args:Nee \appendix_ci_fixed:nn
      { \fp_eval:n { floor((abs(#3) + abs(#4)) * 10^\tl_count:n {#2} / 2 + 0.5) } }
      { \fp_eval:n { 10^\tl_count:n {#2} } }
  }
\cs_new:Npn \appendix_ci_fixed:nn #1#2
  {
    \int_div_truncate:nn {#1}{#2} .
    \exp_args:Ne \tl_tail:n { \int_eval:n { #2 + \int_mod:nn {#1}{#2} } }
  }
\ExplSyntaxOff

\begin{table}[!ht]
\centering\small\setlength{\tabcolsep}{3.4pt}
\newcommand{\hfmodel}[1]{\texttt{#1}}
\caption{Base models and average loss in nats on 3,900 documents at lengths 64, 256 and 512. The edit layer and neuron are indexed from zero. $a^*$ is the fixed activation, rounded for display. C, B, I and E denote causal attention, bidirectional attention, isolation and the single-neuron edit. $R_E$ is edit recovery in percent.}\label{tab:loss}
\renewcommand{\arraystretch}{0.94}\begin{tabular}{@{}lrrrrrrrrl@{}}\toprule
Model & Edit layer & Neuron & $a^*$ & C & B & I & E & $R_E$ & Hugging Face repository\\\midrule
Llama-3.2-1B & 1 & 1417 & \tableNumber{-1197.473} & 2.234 & 6.300 & 2.691 & 2.775 & 86.7 & \hfmodel{meta-llama/Llama-3.2-1B} \\
Llama-3.2-3B & 1 & 1419 & \tableNumber{-761.710} & 2.039 & 6.225 & 3.013 & 3.108 & 74.5 & \hfmodel{meta-llama/Llama-3.2-3B} \\
Llama-3.1-8B & 1 & 2427 & \tableNumber{-591.707} & 1.867 & 7.527 & 2.793 & 2.932 & 81.2 & \hfmodel{meta-llama/Llama-3.1-8B} \\
\addlinespace[3pt]
Qwen2.5-0.5B & 2 & 813 & \tableNumber{-1673.169} & 2.430 & 4.210 & 2.603 & 2.609 & 89.9 & \hfmodel{Qwen/Qwen2.5-0.5B} \\
Qwen2.5-1.5B & 1 & 5601 & 4067.319 & 2.136 & 6.031 & 2.986 & 2.801 & 82.9 & \hfmodel{Qwen/Qwen2.5-1.5B} \\
Qwen2.5-3B & 2 & 3189 & 4085.406 & 2.027 & 3.682 & 2.156 & 2.146 & 92.8 & \hfmodel{Qwen/Qwen2.5-3B} \\
Qwen2.5-7B & 3 & 1526 & 221.384 & 1.916 & 3.402 & 2.587 & 2.649 & 50.7 & \hfmodel{Qwen/Qwen2.5-7B} \\
Qwen2.5-14B & 4 & 11696 & 6550.891 & 1.776 & 3.929 & 1.914 & 1.917 & 93.5 & \hfmodel{Qwen/Qwen2.5-14B} \\
\addlinespace[3pt]
Qwen3-0.6B & 2 & 55 & 3676.920 & 2.377 & 5.791 & 2.716 & 2.767 & 88.6 & \hfmodel{Qwen/Qwen3-0.6B-Base} \\
Qwen3-1.7B & 2 & 1821 & \tableNumber{-15063.243} & 2.146 & 3.855 & 2.427 & 2.432 & 83.3 & \hfmodel{Qwen/Qwen3-1.7B-Base} \\
Qwen3-4B & 6 & 8046 & \tableNumber{-3683.066} & 1.990 & 3.475 & 2.068 & 2.073 & 94.4 & \hfmodel{Qwen/Qwen3-4B-Base} \\
Qwen3-8B & 6 & 5723 & 4835.209 & 1.890 & 2.529 & 1.956 & 1.959 & 89.1 & \hfmodel{Qwen/Qwen3-8B-Base} \\
Qwen3-14B & 6 & 6972 & 6868.112 & 1.823 & 2.255 & 1.887 & 1.885 & 85.6 & \hfmodel{Qwen/Qwen3-14B-Base} \\
\addlinespace[3pt]
Mistral-7B & 1 & 7310 & 51.876 & 1.633 & 3.952 & 1.991 & 2.069 & 81.2 & \hfmodel{mistralai/Mistral-7B-v0.1} \\
\bottomrule\end{tabular}
\end{table}

\paragraph{Calibration.} We scan the first 60,000 vocabulary entries for a space marker followed by at least three English letters, keeping up to 15,000 distinct matches in order, ignoring case. We shuffle with seed 0 and take two disjoint sets of 256 tokens. For calibration activations and single-token norms we take the lower of the two middle observations.

The first set locates the jump. The second determines the direction, contributions and activation value. The 256 reference documents supply the in-context comparison in Figure~\ref{fig:locate} and help determine the ablation order in Appendix~\ref{app:zero}. They play no part in choosing the edit.

Let $m_l$ denote the mean residual vector over the first sample of 256 single-token inputs after $l$ layers and set $h=\lfloor L/2\rfloor$ for a model with $L$ layers. We select $d=\arg\max_i |m_{h,i}|$ and locate the \emph{jump layer}, whose zero-based index $s$ maximizes $|m_{l+1,d}|-|m_{l,d}|$ over $0\le l<h$. We examine the MLPs at $s$ and its immediate neighbors.

On the second sample, we normalize the mean residual vector after $s+1$ layers to obtain $u$. For each candidate layer we use this same $u$ to compute the net projection $\sum_n C_n$. Let $M$ be the largest of these projections. If $M>0.2|m_{h,d}|$, we choose the earliest candidate layer with net projection above $0.2M$ as the \emph{edit layer} and maximize $|C_n|$ there. Otherwise we choose the largest signed contribution across candidate layers. All 14 models satisfied $M>0.2|m_{h,d}|$. We call the last candidate layer with net projection above $0.2M$ the \emph{last contributing layer}. The jump layer, edit layer and last contributing layer coincide in 11 of the 14 models.

Across the original calibration and ten repeats, the largest within-model range in edit recovery on the first 256 evaluation documents is 0.53 percentage points.

\paragraph{Numerics.} We use float32 for calibration and forward passes, with TF32 and automatic mixed precision disabled, and float64 for statistics.

\clearpage
\section{The first row of the mask}\label{app:rows}
Let $C$ and $B$ denote the causal and bidirectional losses. Under $F$ (first row open), we let the first token read the entire prefix while the others retain causal attention. Under $O$ (other rows open), the first token reads only itself and all others can read the entire prefix. We apply each mask in every layer.

Opening the first row costs $F-C$ on the dashed path in Figure~\ref{fig:routes} and $B-O$ on the blue path. The difference $(B-O)-(F-C)$ is positive in all 14 models (Table~\ref{tab:mask}). Opening the first row alone accounts for 0.8--71.5\% of the full increase.

\begin{table}[!ht]
\centering\small
\caption{Mean losses in nats for the four masks on 3,900 documents at lengths 64, 256 and 512. The interaction measures how much more it costs to open the first row when the other rows are already open. The last column is $100(B-O)/(B-C)$.}\label{tab:mask}
\renewcommand{\arraystretch}{0.94}\begin{tabular}{@{}lrrrrrr@{}}\toprule
Model & $C$ & $F$ & $O$ & $B$ & Interaction (nats) & Recovered (\%)\\\midrule
Llama-3.2-1B & 2.234 & 4.701 & 2.723 & 6.300 & \asymCI{1.11}{0.06}{0.05} & 88.0 \\
Llama-3.2-3B & 2.039 & 4.112 & 2.984 & 6.225 & \asymCI{1.17}{0.06}{0.07} & 77.4 \\
Llama-3.1-8B & 1.867 & 3.727 & 2.803 & 7.527 & \asymCI{2.86}{0.09}{0.08} & 83.5 \\
\addlinespace[3pt]
Qwen2.5-0.5B & 2.430 & 3.703 & 2.597 & 4.210 & \symCI{0.34}{0.03} & 90.6 \\
Qwen2.5-1.5B & 2.136 & 2.581 & 2.997 & 6.031 & \symCI{2.59}{0.07} & 77.9 \\
Qwen2.5-3B & 2.027 & 2.211 & 2.171 & 3.682 & \asymCI{1.33}{0.04}{0.05} & 91.3 \\
Qwen2.5-7B & 1.916 & 1.939 & 2.579 & 3.402 & \asymCI{0.80}{0.04}{0.03} & 55.4 \\
Qwen2.5-14B & 1.776 & 1.854 & 1.906 & 3.929 & \symCI{1.95}{0.05} & 94.0 \\
\addlinespace[3pt]
Qwen3-0.6B & 2.377 & 4.520 & 2.713 & 5.791 & \asymCI{0.94}{0.05}{0.06} & 90.2 \\
Qwen3-1.7B & 2.146 & 3.356 & 2.429 & 3.855 & \asymCI{0.22}{0.03}{0.04} & 83.5 \\
Qwen3-4B & 1.990 & 2.653 & 2.071 & 3.475 & \asymCI{0.74}{0.04}{0.03} & 94.5 \\
Qwen3-8B & 1.890 & 2.177 & 1.952 & 2.529 & \symCI{0.29}{0.02} & 90.3 \\
Qwen3-14B & 1.823 & 1.942 & 1.883 & 2.255 & \asymCI{0.25}{0.03}{0.02} & 86.2 \\
\addlinespace[3pt]
Mistral-7B & 1.633 & 1.653 & 2.025 & 3.952 & \asymCI{1.91}{0.05}{0.06} & 83.1 \\
\bottomrule\end{tabular}
\end{table}

\paragraph{Other positions that attract attention.} In Mistral-7B, opening the first row alone costs little. Could another token serve a similar role? Following the observation of attention sinks in middle layers \citep{secondary}, we identify the two interior tokens receiving the most attention under $F$ on each of 256 prefixes of length 256. We average over other query positions, heads and layers above the last contributing layer (Appendix~\ref{app:method}).

We let both tokens read the entire prefix under $C$ and $F$. For comparison, we match each to the nearest unused interior position outside the top eight, matching letters or digits versus punctuation or whitespace when possible (Table~\ref{tab:other}).

\begin{table}[!ht]
\centering\small\setlength{\tabcolsep}{4pt}
\caption{We rank interior tokens under $F$ on 256 prefixes of length 256. Both attention columns track the token ranked first under $F$. Costs are loss increases (nats) from opening the rows of the two highest-ranked interior tokens together or those of their matched controls. Change is the difference between selected and matched costs under $F$ minus that difference under $C$.}\label{tab:other}
\renewcommand{\arraystretch}{0.94}\begin{tabular}{@{}lrrrrrrr@{}}\toprule
&\multicolumn{2}{c}{Attention (\%)}&\multicolumn{2}{c}{Causal ($C$)}&\multicolumn{2}{c}{First open ($F$)}&\\
\cmidrule(lr){2-3}\cmidrule(lr){4-5}\cmidrule(lr){6-7}
Model & $C$ & $F$ & Selected & Matched & Selected & Matched & Change (nats)\\\midrule
Llama-3.2-1B & 0.2 & 8.1 & 0.13 & 0.00 & 0.71 & \tableNumber{-0.00} & \symCI{0.59}{0.25} \\
Llama-3.2-3B & 0.2 & 22.5 & 0.01 & 0.01 & 1.12 & 0.11 & \asymCI{1.00}{0.26}{0.24} \\
Llama-3.1-8B & 0.2 & 29.9 & 0.00 & \tableNumber{-0.00} & 2.09 & 0.15 & \asymCI{1.94}{0.38}{0.35} \\
\addlinespace[3pt]
Qwen2.5-0.5B & 1.1 & 1.3 & 0.00 & \tableNumber{-0.00} & 0.02 & 0.00 & \asymCI{0.01}{0.06}{0.04} \\
Qwen2.5-1.5B & 1.1 & 19.7 & \tableNumber{-0.00} & 0.00 & 0.84 & 0.02 & \asymCI{0.83}{0.23}{0.21} \\
Qwen2.5-3B & 1.9 & 24.3 & \tableNumber{-0.00} & 0.00 & 0.45 & 0.01 & \asymCI{0.45}{0.15}{0.14} \\
Qwen2.5-7B & 3.5 & 42.2 & 0.00 & 0.00 & 0.08 & 0.00 & \asymCI{0.08}{0.06}{0.04} \\
Qwen2.5-14B & 0.3 & 49.4 & 0.00 & 0.00 & 0.33 & 0.02 & \symCI{0.32}{0.13} \\
\addlinespace[3pt]
Qwen3-0.6B & 0.5 & 1.1 & 0.00 & 0.00 & \tableNumber{-0.02} & \tableNumber{-0.05} & \asymCI{0.02}{0.07}{0.06} \\
Qwen3-1.7B & 0.5 & 4.3 & 0.01 & 0.00 & 0.09 & 0.00 & \asymCI{0.09}{0.06}{0.07} \\
Qwen3-4B & 0.7 & 18.3 & 0.00 & 0.00 & 0.22 & 0.04 & \symCI{0.18}{0.09} \\
Qwen3-8B & 0.4 & 16.7 & \tableNumber{-0.00} & 0.00 & 0.07 & 0.01 & \symCI{0.07}{0.06} \\
Qwen3-14B & 0.3 & 33.7 & 0.00 & \tableNumber{-0.00} & 0.04 & \tableNumber{-0.00} & \symCI{0.04}{0.06} \\
\addlinespace[3pt]
Mistral-7B & 47.2 & 53.5 & 0.02 & 0.00 & 1.42 & 0.00 & \asymCI{1.39}{0.24}{0.23} \\
\bottomrule\end{tabular}
\end{table}

In Llama-3.1-8B, opening the first row raises attention to the leading interior token from 0.2\% to 29.9\%. In Mistral-7B, that token already attracted the most attention under $C$ in 89\% of prefixes.

\clearpage
\section{Controls and sensitivity}\label{app:checks}
\begin{figure}[!ht]
\centering\includegraphics[width=.94\linewidth]{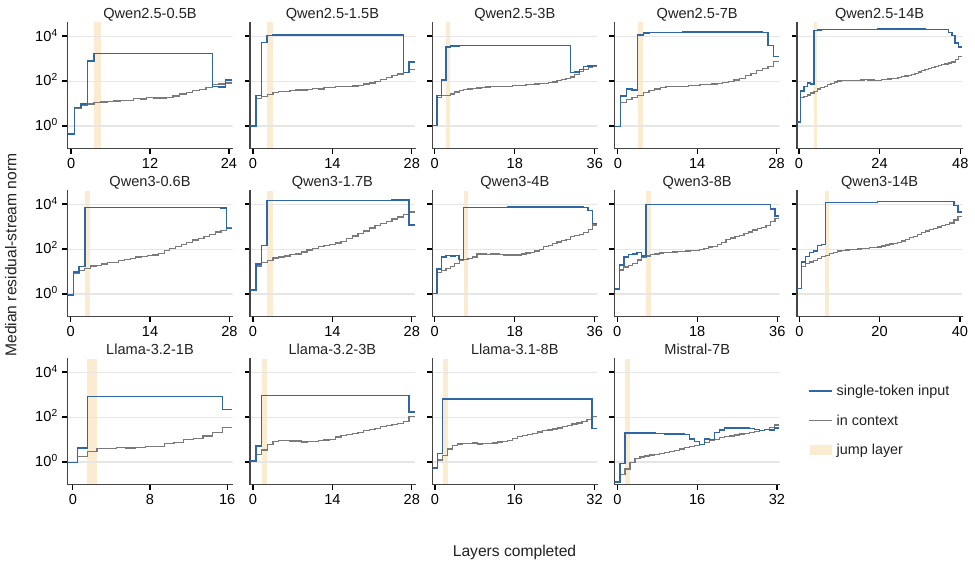}
\caption{Holding the token fixed. For each of the first 1,000 evaluation documents, we compare the sixth token alone (blue) and in its original 64-token prefix under bidirectional attention (gray). Each horizontal segment shows the median residual-stream norm at one layer on a log scale. Yellow marks the layer where the absolute mean of the selected coordinate increases most (Appendix~\ref{app:method}). Layer count 0 denotes the input embedding.}\label{fig:matched}
\end{figure}

\paragraph{Holding the token fixed.} At the output of the edit layer (Table~\ref{tab:loss}), we divide the sixth token's residual-stream norm when supplied alone by its norm in context for each document. The median ratio ranges from 38 to 538 across models (Figure~\ref{fig:matched}).

\paragraph{Agreement on individual prefixes.} On the 3,900 documents at all three lengths, the median across models of the mean absolute loss gap from isolation falls from 2.05 to 0.15 nats after editing. Median top-1 agreement is 93.4\% between the edit and isolation, but only 74.6\% between the edit and causal attention.

\paragraph{Second corpus.} We use 441 non-overlapping passages from 60 articles in the WikiText-2 raw test split \citep{wiki}. At lengths 64, 256 and 512 the edit recovers a median of 89.0\% across models, with a range of 58.5--101.1\%.

{\interlinepenalty=10000
\paragraph{Random edits.} For each model, we test 200 random edits on 256-token prefixes from 128 evaluation documents. We overwrite one activation at a time, drawing 100 neurons from the edit layer and 50 from the first third of the network. The other 50 edits add random vectors to the edit layer's MLP output. We match the norm of each replacement contribution or added vector to $\|a^*w_n\|_2$. We measure gain as the reduction in loss from the bidirectional baseline. In Qwen2.5-7B, one edit in the first third achieved 121\% of the selected edit's gain.

In a separate comparison, we rank all neurons in the edit layer except the target by the norm of their output at their median single-token activation. We set each of the top 30 to its own median in turn. We divide each gain by the target's gain on the same 128 prefixes, then average first over neurons and then over models.\par}

\paragraph{Implementation check.} JAX selects the same neurons as float32 PyTorch in all 14 models, with edit recovery differing by less than 0.002 percentage points on the first 256 evaluation documents at all three lengths.

\begin{figure}[!ht]
\centering\includegraphics[width=.94\linewidth]{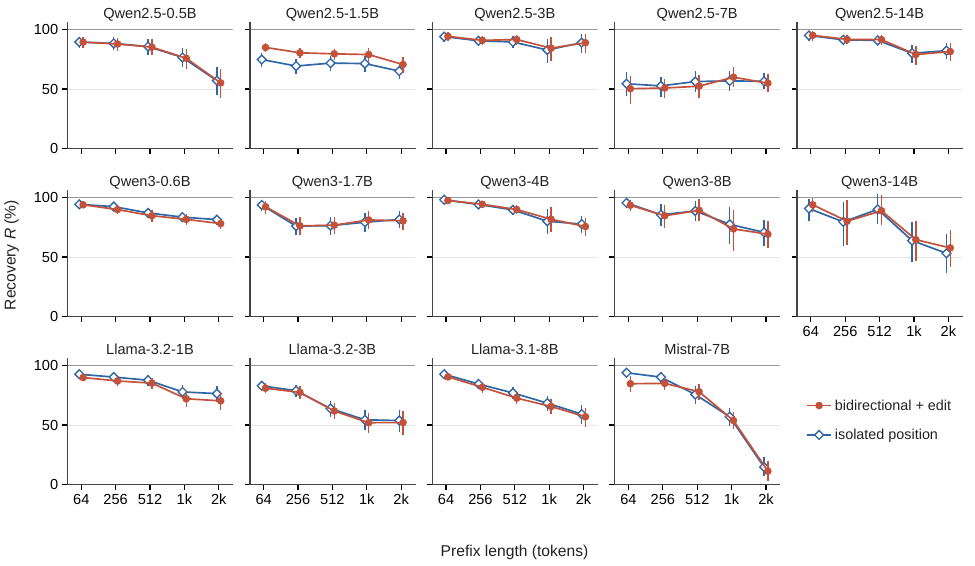}
\caption{Recovery on 256 long documents at lengths 64, 256, 512, 1,024 and 2,048 without an added BOS token. We intervene at the sixth position throughout. Vertical bars show paired 95\% bootstrap intervals.}\label{fig:long}\end{figure}

\clearpage
\paragraph{Longer prefixes.} We sample 256 of the 1,122 evaluation documents exceeding 2,048 tokens under every tokenizer (seed 0) and use the same documents at all five lengths (Figure~\ref{fig:long}).

\paragraph{Position of the intervention.} Moving the edit from the sixth position to the first on the main sample changes recovery by a median of 0.08 percentage points in absolute value and at most 0.70 points. On the first 256 evaluation documents at length 256, we move the same edit to each of eight positions, keeping the layer, neuron and activation value fixed. In separate runs we isolate each position in turn (Table~\ref{tab:scan}).

Across the seven interior positions, the median within-model range in recovery is 2.65 percentage points for the edit and 4.40 for isolation. Recovery is lowest at position 251 in 11 models for the edit and nine for isolation. At the sixth position, the two interventions differ by more than five points in two models on this smaller sample (Table~\ref{tab:isoscan}).

\begin{table}[!ht]
\centering\small
\caption{Median recovery (\%) by position across 14 models on 256-token prefixes from the first 256 evaluation documents. Positions start at 1. We use position 6 in the main evaluation.}\label{tab:scan}
\begin{tabular}{@{}lrrrrrrrr@{}}\toprule
Position & 1 & 2 & 3 & 6 & 21 & 65 & 129 & 251\\\midrule
Edit & 88.7 & 88.3 & 88.5 & 88.6 & 87.8 & 88.1 & 88.0 & 85.4 \\
Isolation & 89.0 & 89.6 & 89.8 & 89.7 & 89.8 & 89.0 & 89.9 & 84.6 \\
\bottomrule\end{tabular}
\end{table}

\begin{table}[!ht]
\centering\small
\caption{Sixth-position differences exceeding five percentage points on the 256 prefixes in Table~\ref{tab:scan}. The last column shows edit minus isolation.}\label{tab:isoscan}
\begin{tabular}{@{}lrrr@{}}\toprule
Model & Edit (\%) & Isolation (\%) & Difference (pp)\\\midrule
Qwen2.5-1.5B & 87.1 & 80.8 & \asymCI{6.3}{4.8}{4.1} \\
Qwen2.5-7B & 40.5 & 45.8 & \asymCI{-5.3}{5.5}{5.4} \\
\bottomrule\end{tabular}
\end{table}

\clearpage
\paragraph{Input conventions.} With BOS prepended, we still intervene on the sixth text token, now the seventh input token. We recompute both baselines with BOS on all 3,900 evaluation documents (Table~\ref{tab:format}).

\begin{table}[!ht]
\centering\small
\caption{Default prefix on 3,900 documents at lengths 64, 256 and 512, counting text tokens only. Losses are in nats, with the same four conditions as Table~\ref{tab:loss}. $R_I$ and $R_E$ denote recovery from isolation and the single-neuron edit, respectively, with BOS included throughout.}\label{tab:format}
\begin{tabular}{@{}lrrrrrr@{}}\toprule
Model & Causal & Bidirectional & Isolated & Edited & $R_I$ (\%) & $R_E$ (\%)\\\midrule
Llama-3.2-1B & 2.216 & 2.652 & 2.360 & 2.375 & 66.8 & 63.4 \\
Llama-3.2-3B & 2.027 & 3.532 & 2.839 & 2.944 & 46.1 & 39.1 \\
Llama-3.1-8B & 1.854 & 3.049 & 2.549 & 2.632 & 41.8 & 34.8 \\
\addlinespace[3pt]
Mistral-7B & 1.632 & 1.842 & 1.822 & 1.828 & 9.9 & 6.7 \\
\bottomrule\end{tabular}
\end{table}

\section{Replacing one hidden state}\label{app:state}

For the Mean column in Table~\ref{tab:patch}, we average the residual-stream vectors at the output of the edit layer over the second sample of 256 single-token inputs. We use this same vector for every passage within a model.

\begin{table}[!ht]
\centering\small
\caption{Recovery (\%) for interventions at the sixth position. Left, the main evaluation at lengths 64, 256 and 512. Patch uses the isolated vector from the same passage. Difference is patch minus isolation. Right, 256-token prefixes. Scale multiplies the bidirectional vector by 100 and Mean replaces it with the single-token mean.}\label{tab:patch}
\begin{tabular}{@{}lrrrr@{\hspace{1.8em}}rr@{}}\toprule
&\multicolumn{4}{c}{3,900 documents}&\multicolumn{2}{c}{256 documents}\\
\cmidrule(lr){2-5}\cmidrule(l){6-7}
Model & Isolation & Edit & Patch & Difference (pp) & Scale & Mean\\\midrule
Llama-3.2-1B & 88.8 & 86.7 & 86.7 & \asymCI{-2.0}{0.2}{0.3} & \tableNumber{-0.5} & 90.3 \\
Llama-3.2-3B & 76.7 & 74.5 & 74.6 & \asymCI{-2.2}{0.3}{0.2} & \tableNumber{-1.2} & 75.1 \\
Llama-3.1-8B & 83.6 & 81.2 & 81.5 & \symCI{-2.1}{0.2} & \tableNumber{-2.5} & 79.0 \\
\addlinespace[3pt]
Qwen2.5-0.5B & 90.3 & 89.9 & 89.9 & \asymCI{-0.3}{0.0}{0.1} & \tableNumber{-8.3} & 93.5 \\
Qwen2.5-1.5B & 78.2 & 82.9 & 78.0 & \asymCI{-0.2}{0.1}{0.2} & 0.3 & 87.2 \\
Qwen2.5-3B & 92.2 & 92.8 & 92.0 & \asymCI{-0.2}{0.1}{0.2} & 0.4 & 91.8 \\
Qwen2.5-7B & 54.9 & 50.7 & 54.1 & \asymCI{-0.8}{0.3}{0.2} & \tableNumber{-3.1} & 47.4 \\
Qwen2.5-14B & 93.6 & 93.5 & 93.6 & \symCI{-0.1}{0.1} & 0.3 & 95.0 \\
\addlinespace[3pt]
Qwen3-0.6B & 90.1 & 88.6 & 90.1 & \symCI{0.1}{0.1} & 1.4 & 89.7 \\
Qwen3-1.7B & 83.6 & 83.3 & 83.2 & \asymCI{-0.4}{0.2}{0.1} & 1.2 & 86.8 \\
Qwen3-4B & 94.8 & 94.4 & 94.7 & \asymCI{-0.1}{0.1}{0.2} & 0.9 & 94.0 \\
Qwen3-8B & 89.6 & 89.1 & 89.3 & \asymCI{-0.4}{0.4}{0.3} & 1.2 & 90.5 \\
Qwen3-14B & 85.2 & 85.6 & 85.2 & \symCI{0.0}{0.4} & \tableNumber{-0.2} & 85.8 \\
\addlinespace[3pt]
Mistral-7B & 84.6 & 81.2 & 79.0 & \symCI{-5.6}{0.5} & 0.5 & 79.1 \\
\bottomrule\end{tabular}
\end{table}

\setlength{\intextsep}{9pt}
\clearpage
\section{Joint ablation and compensation}\label{app:zero}
We evaluate on 1,000 documents at all three lengths. At the last contributing layer, we take the mean residual vector on the second single-token sample and subtract the mean at the sixth position in the 256 bidirectional reference prefixes (64 tokens each). We normalize this difference. We rank neurons up to that layer in two ways. The first projects each neuron's output along this direction, using the difference in mean activation. The second averages activation times the gradient of the residual projection over isolated inputs.

We pool the top 40 from each ranking and remove the original target first (Table~\ref{tab:zero}). At each step we add the neuron that leaves the smallest mean projection on the single-token sample. The search can cross layers and need not find a minimal set. In Qwen3-4B it selects the top five neurons in Figure~\ref{fig:locate}c.

\begin{table}[!ht]
\centering\small\renewcommand{\arraystretch}{0.92}
\caption{Recovery (\%) with $x_6$ isolated (1,000 documents). Restore edits $x_{11}$ after all five removals. The 20\% cutoff in Figure~\ref{fig:ablate}d is descriptive.}\label{tab:zero}
\begin{tabular}{@{}lrrrr@{}}\toprule
Model & Isolated & Zero 1 & Zero 5 & Restore\\\midrule
Llama-3.2-1B & \asymCI{88.5}{1.2}{1.1} & \asymCI{61.6}{1.7}{1.8} & \asymCI{9.7}{1.4}{1.5} & \asymCI{88.1}{1.1}{1.2} \\
Llama-3.2-3B & \symCI{76.6}{1.6} & \symCI{62.1}{1.9} & \asymCI{-0.2}{1.5}{1.4} & \asymCI{74.3}{1.6}{1.7} \\
Llama-3.1-8B & \asymCI{83.8}{1.1}{1.2} & \asymCI{77.9}{1.4}{1.5} & \symCI{-1.4}{1.8} & \asymCI{80.9}{1.3}{1.2} \\
\addlinespace[3pt]
Qwen2.5-0.5B & \asymCI{90.9}{1.5}{1.3} & \asymCI{62.6}{2.8}{2.9} & \asymCI{-40.7}{6.2}{6.6} & \symCI{89.7}{1.5} \\
Qwen2.5-1.5B & \asymCI{78.6}{1.8}{2.0} & \symCI{78.5}{1.9} & \symCI{76.3}{1.9} & \symCI{83.4}{1.3} \\
Qwen2.5-3B & \asymCI{92.1}{1.5}{1.6} & \asymCI{90.5}{1.6}{1.7} & \symCI{82.9}{2.0} & \asymCI{92.8}{1.4}{1.5} \\
Qwen2.5-7B & \asymCI{55.8}{3.0}{2.9} & \asymCI{55.8}{3.0}{2.9} & \asymCI{53.9}{3.0}{2.9} & \symCI{55.0}{3.0} \\
Qwen2.5-14B & \asymCI{93.2}{1.2}{1.4} & \asymCI{93.1}{1.3}{1.4} & \asymCI{89.0}{1.5}{1.7} & \symCI{93.1}{1.3} \\
\addlinespace[3pt]
Qwen3-0.6B & \symCI{90.4}{1.0} & \asymCI{90.4}{1.0}{1.1} & \asymCI{74.2}{1.6}{1.8} & \asymCI{88.7}{1.0}{1.2} \\
Qwen3-1.7B & \asymCI{84.7}{1.9}{2.0} & \asymCI{0.6}{1.0}{0.9} & \symCI{0.7}{0.9} & \asymCI{84.0}{1.9}{2.0} \\
Qwen3-4B & \asymCI{94.4}{1.2}{1.3} & \asymCI{94.0}{1.3}{1.2} & \asymCI{5.3}{3.2}{3.4} & \symCI{93.8}{1.3} \\
Qwen3-8B & \symCI{91.2}{2.5} & \symCI{90.3}{2.6} & \asymCI{-10.9}{5.0}{5.3} & \asymCI{89.7}{2.6}{2.7} \\
Qwen3-14B & \asymCI{86.0}{3.8}{4.1} & \asymCI{49.5}{7.7}{9.0} & \asymCI{37.7}{9.1}{10.5} & \asymCI{86.7}{3.7}{4.0} \\
\addlinespace[3pt]
Mistral-7B & \asymCI{85.4}{1.6}{1.7} & \symCI{-1.6}{1.8} & \asymCI{-8.8}{3.0}{3.4} & \asymCI{70.1}{2.7}{3.0} \\
\bottomrule\end{tabular}
\end{table}

In Qwen3-4B, editing $x_{11}$ lowers loss by 1.293 nats after we zero the five neurons at $x_6$ but raises it by 0.003 nats with all five intact.

\paragraph{Position and perturbation controls.} Table~\ref{tab:natural} compares ablation at the first and sixth positions under causal attention. In Mistral-7B, the cost is higher at the sixth position (0.083 versus 0.037 nats).

For the random controls we use the first 256 documents at length 256. We draw neurons outside the candidate pool, matching the number removed in each layer. Alternatively, we leave them intact and subtract a random vector in each affected layer matching the norm of the five neurons' combined contribution there.

\begin{table}[!ht]
\centering\small\renewcommand{\arraystretch}{0.92}
\caption{Left, causal loss increase (nats) after five removals on 1,000 documents at all three lengths. Right, recovery (\%) with $x_6$ isolated on 256 documents at length 256. Random controls average ten draws.}\label{tab:natural}
\begin{tabular}{@{}lrrrrr@{}}\toprule
&\multicolumn{2}{c}{Causal loss increase}&\multicolumn{3}{c}{Isolation recovery}\\
\cmidrule(lr){2-3}\cmidrule(lr){4-6}
Model & First & Sixth & Selected five & Random five & Random direction\\\midrule
Llama-3.2-1B & \asymCI{2.790}{0.116}{0.115} & 0.001 & 13.5 & 91.4 & \tableNumber{-11.1} \\
Llama-3.2-3B & \asymCI{3.094}{0.120}{0.117} & 0.000 & \tableNumber{-2.5} & 78.0 & \tableNumber{-40.6} \\
Llama-3.1-8B & \asymCI{4.227}{0.154}{0.147} & 0.000 & 0.5 & 80.1 & \tableNumber{-19.1} \\
\addlinespace[3pt]
Qwen2.5-0.5B & \symCI{1.144}{0.074} & \tableNumber{-0.000} & \tableNumber{-35.3} & 93.9 & \tableNumber{-31.0} \\
Qwen2.5-1.5B & \symCI{0.008}{0.005} & \tableNumber{-0.000} & 79.0 & 80.8 & 49.3 \\
Qwen2.5-3B & \asymCI{0.041}{0.013}{0.012} & \tableNumber{-0.000} & 78.6 & 90.5 & \tableNumber{-12.7} \\
Qwen2.5-7B & \asymCI{0.003}{0.002}{0.003} & \tableNumber{-0.000} & 42.3 & 45.8 & 44.6 \\
Qwen2.5-14B & \symCI{0.038}{0.011} & \tableNumber{-0.000} & 89.4 & 95.1 & \tableNumber{-76.6} \\
\addlinespace[3pt]
Qwen3-0.6B & \asymCI{0.417}{0.045}{0.043} & \tableNumber{-0.000} & 72.5 & 89.3 & \tableNumber{-16.8} \\
Qwen3-1.7B & \symCI{1.163}{0.075} & 0.000 & 2.4 & 87.5 & \tableNumber{-12.6} \\
Qwen3-4B & \asymCI{0.825}{0.067}{0.063} & 0.000 & 13.2 & 93.9 & 6.3 \\
Qwen3-8B & \asymCI{0.519}{0.051}{0.049} & \tableNumber{-0.000} & \tableNumber{-11.6} & 91.6 & \tableNumber{-37.5} \\
Qwen3-14B & \symCI{0.073}{0.017} & \tableNumber{-0.000} & 46.5 & 85.5 & \tableNumber{-212.1} \\
\addlinespace[3pt]
Mistral-7B & \symCI{0.037}{0.014} & 0.083 & \tableNumber{-8.9} & 90.1 & \tableNumber{-36.3} \\
\bottomrule\end{tabular}
\end{table}

\end{document}